\documentclass[pdflatex,sn-mathphys-num]{sn-jnl}
\usepackage{graphicx}%
\usepackage{multirow}%
\usepackage{amsmath,amssymb,amsfonts}%
\usepackage{amsthm}%
\usepackage{mathrsfs}%
\usepackage[title]{appendix}%
\usepackage{xcolor}%
\usepackage{textcomp}%
\usepackage{manyfoot}%
\usepackage{booktabs}%
\usepackage{algorithm}%
\usepackage{algorithmicx}%
\usepackage{algpseudocode}%
\usepackage{adjustbox}
\usepackage{amssymb}
\usepackage{amsmath}
 
\usepackage{graphicx}
\usepackage{epsfig}
\usepackage{graphics}
\usepackage{listings}
\usepackage{natbib}  
\bibstyle{abbrvnat}
\usepackage{float}
\usepackage{subfig}
\usepackage{tabularx}
\usepackage{array}
\usepackage{caption}
\usepackage{epstopdf}
\usepackage{pifont} 
\usepackage{amssymb,amsmath}
\usepackage{color}
\usepackage[usenames,dvipsnames,svgnames,table]{xcolor}
\usepackage{float}
\usepackage{booktabs}
\usepackage{tabularx}
\usepackage{blindtext}
\usepackage{threeparttable} 
\usepackage{lipsum}

\theoremstyle{thmstyleone}%
\theoremstyle{thmstyletwo}%
\theoremstyle{thmstylethree}%

\begin{document}

\title[Article Title]{GNN-GVAE pipeline for DNA-gyrase inhibitor antibiotic discovery: a case study on ChEMBL data}


\author[1]{\fnm{Mohamed} \sur{Maharoof}}\email{ae5961@coventry.ac.uk}

\author[2]{\fnm{Alireza} \sur{Daneshkhah}}\email{alireza.daneshkhah@eau.ac.ae}

\author[3]{\fnm{Amir} \sur{Ghajar}}\email{amir.ghajar@uhcw.nhs.uk}

\author[4]{\fnm{Fei} \sur{He}}\email{ad0067@coventry.ac.uk}

\author*[1,4]{\fnm{Omid} \sur{Chatrabgoun}}\email{ad8337@coventry.ac.uk}

\affil[1]{School of Science, Coventry University, Coventry, UK }

\affil[2]{Faculty of Mathematics and Data Science, Emirates Aviation University, Dubai, UAE}

\affil[3]{Clinical Pharmacist, University Hospital Coventry and Warwickshire, Coventry, UK}

\affil[4]{Research Centre for Computational Science and Mathematical Modelling, Coventry University, Coventry, UK.}


\abstract{A DNA-gyrase inhibitor antibiotic is a type of antibacterial drug that kills bacteria by blocking the DNA-gyrase enzyme, which bacteria need to copy and repair their DNA. Discovering new drugs in this class is critically important because they offer a potent way to combat resistant bacterial infections, especially for Gram-negative bacteria like E. coli, where many existing antibiotics are failing. In this study, we present a GNN–GVAE pipeline applied as a case study for DNA-gyrase inhibitor discovery using a curated subset of ChEMBL. A graph neural network is first trained to predict molecular bioactivity from node–edge representations, providing a data-driven Quantitative Structure–Activity Relationship (QSAR) model tailored to this target class. To explore chemical space beyond the training set, we incorporate a Graph Variational Autoencoder (GVAE) that learns a continuous latent representation of molecular graphs and enables the generation of synthetically feasible, chemically valid structures. Although not intended as a novel architecture, the combined predictive–generative framework illustrates how graph-based deep learning can support early-stage antibiotic discovery under data-limited conditions. The case study demonstrates that the model can prioritise known active scaffolds and propose new variants with favourable predicted properties, highlighting the potential and limitations of GNN–GVAE pipelines for assisting target-focused molecular design.}




\maketitle

\section{Introduction}
Drug discovery is a complex and multi-stage process aimed at identifying new therapeutic compounds to combat diseases and improve human health  \cite{Singh2023, Kim2020}. In particular, the discovery of new antibiotics, specifically DNA-gyrase inhibitor, has become an urgent global priority due to the rising threat of antibiotic-resistant bacteria, which poses a significant public health crisis \cite{Kiriiri2020, Halawa2023, Chen2023, Davies2010}. The DNA-gyrase inhibitor antibiotic discovery refers to finding or designing new molecules that block the bacterial enzyme DNA-gyrase, preventing DNA replication and thereby killing or stopping the growth of bacteria. This process traditionally involves identifying DNA targets, screening vast libraries of chemical compounds, and optimizing lead molecules for efficacy and safety through labor intensive experimental procedures  \cite{Manoharan2018, Bains2004, Asgharzadeh2022}. Consequently, the pharmaceutical industry has witnessed a significant surge in Research and Development (R\&D) expenditure for small molecule drugs over the last decades. On average, the cost of developing a single approved drug has escalated to approximately \$2.6 billion \cite{dimasi2016innovation}. Furthermore, the entire process for one approved drug takes approximately 13.5 years from initial discovery to approval. This includes roughly 5.5 years dedicated to drug discovery and an additional 8 years for subsequent stages of drug development  \cite{paul2010improve}. Reducing the overall cost and duration of drug research and development  is a significant challenge for both industry and academia. Given these challenges, leveraging Artificial Intelligence (AI) based on the graph representation and Simplified Molecular Input Line Entry System (SMILE) version of the drugs has emerged as a transformative approach to accelerate and optimize the drug development pipeline, significantly reducing the time and cost associated with discovering new therapeutics \cite{wong2023antibiotics}. \par
Several drug and antibiotic discovery techniques have been developed and evaluated, including those based on recurrent neural networks (RNNs) \cite{Segler2018Generating, Podda}, adversarial autoencoders (AAEs) \cite{Kadurin, Polykovskiy}, and generative adversarial networks (GANs) \cite{Arjovsky2017, Guimaraes, askr2023deeplearning, li2023deeplearning}. While these computational approaches have demonstrated notable success in predicting molecular properties \cite{rodriguez2022svm, 10593107}, generating new compounds \cite{li2022smiles}, and identifying drug-target interactions \cite{chen2021drugtarget}, they often face challenges when dealing with complex molecular structures \cite{askr2023deeplearning1}. These approaches typically rely on fixed feature representations of molecules \cite{nguyenvo2024molecular}, which don't fully capture the intricacies of molecular structures and their interactions \cite{zhao2023fingerprint, sun2022graph, zhang2024chain, liu2023capturing}. This is where graph neural networks (GNNs) emerge as a transformative approach. Recent advancements in GNNs have pushed the boundaries of AI applications in drug discovery by enabling models to learn directly from molecular graph structures \cite{10405789, jiang2021gnnmolecular, zhang2024drug, li2024knowledge}. Molecules naturally align with a graph-based structure, where nodes represent atoms in a molecule, and the edges represent chemical bonds between atoms. Therefore, the GNN representation aligns perfectly with the underlying chemistry of drugs, effectively allowing the relationships between atoms and the overall molecular topology \cite{jiang2021gnnmolecular}. This capability makes GNNs uniquely powerful in predicting molecular bioactivity and designing novel drug candidates \cite{buterez2024transfer}. Despite their predictive strength, the application of GNNs in antibiotic discovery faces critical limitations. GNNs are inherently predictive models and lack the generative capability required to explore new chemical spaces and design structurally novel antibiotics to combat antimicrobial resistance \cite{jin2018junction}. Moreover, GNNs are prone to overfitting to known molecular scaffolds within training datasets, limiting their ability to generalize and propose structurally diverse candidates\cite{yang2019analyzing}. These shortcomings hinder their effectiveness in addressing the urgent need for new antibiotics to tackle drug-resistant pathogens\cite{silver2011challenges}. To overcome these challenges, many research proposes a two-part computational framework. First, a GNN model is trained to predict the bioactivity of molecular graphs, enabling the identification of promising lead compounds. Second, a graph variational autoencoders (GVAEs) is employed to enable de novo molecular graph generation. By encoding molecular structures into a continuous latent space and decoding them into chemically valid graphs, the GVAEs facilitates the discovery of structurally unique and optimized antibiotic candidates. This integrated approach not only explores uncharted regions of chemical space but also reduces overfitting through latent space regularization. Thus, the development of generative models for molecular discovery has progressed from early Variational Autoencoders (VAEs) \cite{Kingma} frameworks to specialized GVAEs. The approaches such as Character VAE \cite{Gomez}, Grammar VAE \cite{Kusner}, and Syntax Directed VAE \cite{Dai}, focused on generating valid SMILES string representations. This foundational work evolved to directly model molecular graphs, leading to models like Junction Tree VAE \cite{Jin}, Regularized Graph VAE \cite{Ma}, Constrained Graph VAE (CGVAE) \cite{Liu}, and Conditional CGVAE \cite{Rigoni}, which represent key advancements in the GNN-GVAE paradigm for structured molecular generation.
\par
These previous works which all of them are Integration of GNNs-GVAEs in computational drug discovery has primarily utilized two separate paradigms: Graph Neural Networks (GNNs) for property prediction and Graph Variational Autoencoders (GVAEs) for overall molecular generation with no specific function whereas drugs with a specific function should have more similar graph representations. This structural similarity should enable more accurate generation. To the best of our knowledge, no research has specifically focused on the de novo generation of antibiotics with a precise mechanism of action, such as DNA-gyrase inhibition. This class of drugs is critically important, as it offers a potent strategy against resistant Gram-negative bacterial infections (e.g., E. coli) by blocking the essential DNA-gyrase enzyme. A key challenge in this targeted discovery task is the severe scarcity of known DNA-gyrase inhibitors, which creates an insufficient dataset for effectively training deep generative models like GNN-GVAEs. In this paper, we address this data limitation by proposing a data augmentation technique. Our method enables the training of a GNN-GVAE pipeline on limited data, with the goal of generating novel and valid DNA-gyrase inhibitor candidates. Our data-augmented generative techniques provide a promising approach for generating DNA-gyrase inhibitor antibiotics that satisfy multiple criteria required for acceptability. \par
The paper is structured as follows: Section 2 outlines the methodology applied in this study. Section 3 describes the dataset, preprocessing and augmentation steps used to prepare the data. Section 4 presents the results, followed by the key findings in DNA-gyrase inhibitor antibiotic discovery. Finally, Sections 5 and 6 provide a detailed discussion and the concluding remarks, respectively.

\section{Methodology}

This research proposes a two-stage computational framework integrating an augmented data GNN for molecular bioactivity prediction and GVAE for novel molecular graph generation. The complete methodology is outlined in two main phases: (1) molecular property prediction using GNN, and (2) de novo molecule generation using GVAE plus data augmentation step for DNA-gyrase inhibitor antibiotic discovery.

\subsection{Molecular Bioactivity Prediction Using GNN}

Initially, a GNN architecture was developed to predict molecular bioactivity based on the augmented data from ChEMBL database. The molecular representations are learned via iterative message passing, where node features are updated by aggregating information from neighboring nodes and connecting edges. The update mechanism for the node representation \( h_v^{(t+1)} \) at layer \( t+1 \) is formally defined as follows:

\begin{equation}
h_v^{(t+1)} = \sigma \left( W^{(t)} h_v^{(t)} + \sum_{u \in \mathcal{N}(v)} M^{(t)}\left( h_v^{(t)}, h_u^{(t)}, e_{uv} \right) \right)
\label{eq:message_passing}
\end{equation}

where:
\begin{itemize}
    \item \( h_v^{(t)} \) denotes the node representation at layer \( t \),
    \item \( M^{(t)}(\cdot) \) is the message function aggregating information from neighboring nodes and their connecting edges,
    \item \( e_{uv} \) represents the edge (bond) features between nodes \( u \) and \( v \),
    \item \( W^{(t)} \) is the learnable weight matrix,
    \item \( \sigma \) is the activation function (ReLU).
\end{itemize}

\begin{figure}[H]
    \centering
    \includegraphics[width=0.999\textwidth, height=0.3\textheight]{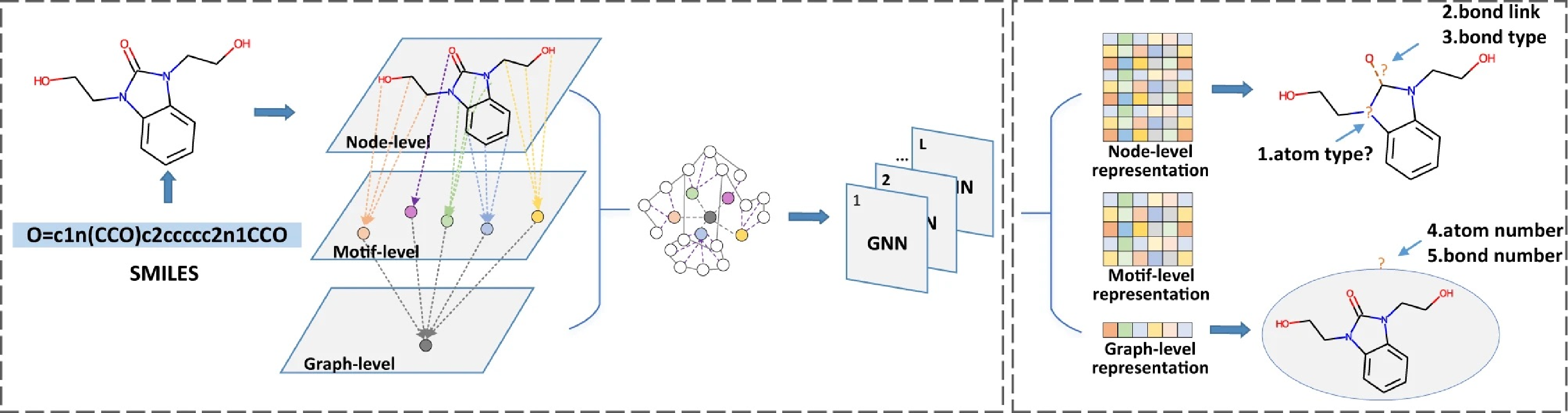}
    \caption{GNN Layers: SMILES-to-GNN conversion process.}
    \label{GNN Layers}
\end{figure}

Following the message-passing layers, a global pooling operation is applied to obtain a fixed-size molecular-level representation. The overall molecular embedding \( h_G \) after \( T \) times message-passing iterations is computed by aggregating node embeddings, as shown in Equation~\eqref{eq:global_pooling}:

\begin{equation}
h_G = \sum_{v \in G} h_v^{(T)}
\label{eq:global_pooling}
\end{equation}

where \( h_G \) represents the final molecular representation, capturing comprehensive structural information necessary for accurate bioactivity prediction and subsequent generative tasks. The proposed GNN model architecture consists of multiple components designed to effectively learn and predict molecular bioactivity. Initially, the Graph Convolutional (GCNConv) layers are employed to iteratively update atomic features through the message-passing mechanism. Following the graph convolutions, global molecular descriptors such as Molecular Weight, AlogP, and Rule-of-5 (RO5) violations are integrated by concatenating them with the final graph embedding, ensuring that both learned structural features and traditional physicochemical properties are considered. This enriched molecular representation is then passed through some fully connected (dense) layers, which progressively transform the embeddings into a single output corresponding to the predicted pChEMBL value as a standardized, negative logarithmic scale $(-Log10)$ of a compound's biological potency (like IC50, EC50, Ki, Kd) used in the ChEMBL database. The Dropout regularization is incorporated between the layers to prevent overfitting and enhance model generalization. The entire molecular graph is summarized into a comprehensive feature vector through a global pooling mechanism, ensuring a unified input for downstream prediction tasks. An overview of the SMILES-to-GNN conversion pipeline, including node-level representation (atoms), motif-level substructures, and full graph-level molecular construction, is illustrated in Figure~\ref{GNN Layers}.

\subsection{De Novo Molecular Graph Generation Using GVAE}

Following molecular bioactivity prediction, a GVAE was implemented to enable the de novo generation of novel molecular structures. Unlike GNNs, which are primarily predictive models, the GVAE framework introduces a generative mechanism capable of exploring uncharted chemical spaces. This approach facilitates the design of structurally novel antibiotics by encoding molecular graphs into a continuous latent space and decoding them into chemically valid molecular structures.

The GVAE architecture consists of two primary components: an encoder and a decoder. The encoder, built upon GNN layers, maps input molecular graphs into a latent space by capturing intricate structural and relational information of atoms and bonds. This latent representation provides a compressed yet chemically meaningful embedding of the molecule. The decoder then reconstructs molecular graphs from sampled latent vectors, ensuring that generated molecules maintain chemical validity and structural coherence. During training, the GVAE model was optimized by minimizing a combination of reconstruction loss, which measures how accurately the decoder reconstructs the original graph, and Kullback–Leibler (KL) divergence, which regularizes the latent space to promote smoothness and diversity. Once trained, the model was capable of sampling latent vectors, decoding them into new molecular graphs, and generating novel compounds beyond those present in the training data. The overall methodology for GVAE-based molecule generation is summarized in Table~\ref{tab:methodology_steps}. The steps involve configuring the model architecture, training the encoder–decoder network, sampling latent representations, and decoding them into molecular graphs. Each generated molecule was converted back into a SMILES string to facilitate downstream evaluation. Since this study aims to generate antibiotics with a specific functional role as DNA-gyrase note inhibitors, we first perform data augmentation based on existing antibiotic molecules to enrich the training set. To address this limitation, SMILES-based data augmentation is employed. Multiple randomised SMILES representations were generated for each molecule, all corresponding to the same chemical structure. Each SMILES string was then converted into a molecular graph and assigned the original bioactivity label. This approach increases the effective size and diversity of the training dataset while preserving chemical validity and has been widely adopted in deep learning–based drug discovery studies.
\begin{table}[ht]
\centering
\caption{Methodology Steps for Drug Discovery Using GVAE.}
\label{tab:methodology_steps}
\begin{tabularx}{\textwidth}{p{3.2cm} >{\raggedright\arraybackslash}X}
    \hline
    \textbf{Step} & \textbf{Description} \\ \hline
    Model Initialization & Configured the GVAE model with a GNN-based encoder and decoder architecture. Set hyperparameters including learning rate, batch size, and latent space dimension. \\ \hline
    Training & Trained the GVAE model for several epochs using the Adam optimizer. Minimized reconstruction loss and KL divergence to optimize graph encoding and decoding. Saved the trained model for molecule generation. \\ \hline
    Molecule Generation & Sampled latent vectors from the trained latent space. Decoded the latent representations into molecular graphs. Converted the generated graphs into SMILES strings for further analysis. \\ \hline
    Drug-Likeness Evaluation & Computed molecular properties using RDKit. Applied Lipinski's Rule of Five. Predicted pChEMBL values using a GNN model. Validated the generated molecules. \\ \hline
    Visualization and Analysis & Generated 2D and 3D molecular visualizations. Analyzed chemical structure, validity, and bioactivity distribution. \\ \hline
\end{tabularx}
\end{table}


To validate the chemical plausibility and drug-likeness of the generated compounds, a series of post-processing steps were applied. First, chemical validity checks ensured that the generated graphs corresponded to realistic molecular structures. Second, drug-likeness properties were assessed using Lipinski’s Rule of Five criteria. Finally, the trained GNN model was employed to predict the pChEMBL values of the generated molecules, providing a bioactivity estimate. 

\section{Dataset, Preprocessing and Augmentation}
\begin{figure}[h]
    \centering
    \includegraphics[width=0.9\textwidth, height=0.2\textheight]{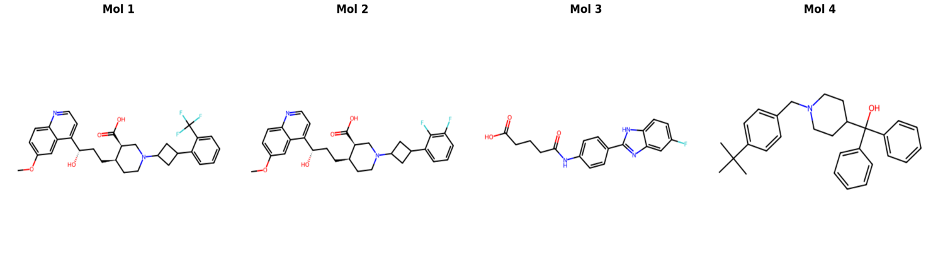}
    \vspace{-0.5cm}
    \caption{The first 4 molecules from the dataset: Ciprofloxacin derivative, Ciprofloxacin-like derivative, Nalidixic acid analog, Flumequine derivative (Sequentially from left to right).}
    \label{Molecules}
\end{figure}

The dataset used in this paper was obtained from the ChEMBL database, a publicly available resource for bioactive molecules with drug-like properties \cite{gaulton2017chembl}. Our dataset comprises approximately 450 small-molecule compounds, each annotated with experimentally determined pChEMBL values that quantify their inhibitory activity against bacterial DNA gyrase, a critical enzyme involved in DNA replication. DNA gyrase, a type II topoisomerase, plays a pivotal role in bacterial DNA replication by introducing negative supercoils into DNA and has been extensively validated as a critical target for antibacterial drug development \cite{maxwell1997dna}. This dataset was selected based on the pivotal role of DNA gyrase as a validated antibacterial target and the availability of high-quality bioactivity annotations. The selected compounds predominantly include fluoroquinolone and quinolone derivatives optimized for antibacterial activity. \\
To ensure data quality and model robustness, several preprocessing steps were performed. First, molecules lacking valid SMILES representations or activity data were removed. All chemical structures were standardized by canonicalization to maintain consistency across molecular representations. Duplicate entries were filtered out to preserve dataset diversity. Outlier detection and removal were applied to eliminate extreme values in key physicochemical properties such as molecular weight (MW), AlogP, and Rule-of-5 violations. These steps ensured that the dataset contained biologically relevant compounds with drug-like characteristics, leading to improved predictive accuracy in subsequent GNN training and GVAE for  generation. Additionally, to assess the dataset's suitability for graph-based learning, the molecular structures were first visualized using RDKit library. Starting from an initial set of 450 experimentally validated DNA-gyrase inhibitor molecules, SMILES-based augmentation was applied by generating 20 randomised SMILES strings for each compound. Each SMILES representation was converted into a molecular graph while retaining the original bioactivity label, resulting in a total of 9000 molecular graphs. This expansion substantially increases training diversity and supports effective graph neural network learning under data-limited conditions. Finally, the SMILES representations of molecules were converted into 2D molecular structures, allowing for an initial examination of chemical diversity, structural properties, and molecular integrity. Figure \ref{Molecules} illustrates the first 4 molecules from the dataset, showcasing their atomic connectivity and functional groups. Table~\ref{tab:small_molecule_activity} 
summarizes the selected molecules along with their biological classifications and associated mechanisms of action targeting DNA gyrase. This visualization and annotation step helped validate molecular representations before constructing graph-based models. This visualization step was helped us in validating molecular representations before constructing graph-based models.
\begin{table}[]
\centering
\scriptsize 
\caption{Selected molecules and their biological activities against DNA gyrase.}
\begin{tabular}{|c|l|l|}
\hline
\textbf{Molecule} & \textbf{Compound Name} & \textbf{Biological Activity} \\
\hline
Mol1 & Ciprofloxacin derivative & DNA gyrase inhibitor \\
Mol2 & Ciprofloxacin-like derivative & Inhibits bacterial DNA gyrase \\
Mol3 & Nalidixic acid analog & Quinolone antibiotic targeting DNA gyrase \\
Mol4 & Flumequine derivative & Inhibits bacterial DNA replication \\
\hline
\end{tabular}
\label{tab:small_molecule_activity}
\end{table}
Following preprocessing, to enable the application of GNN in molecular analysis, a major step in this research involved extracting key structural features by converting each molecule into a graph representation, where atoms (nodes) and bonds (edges) were extracted as key structural features. As shown in Table~\ref{tab:feature_types}, the extracted features include node-level, edge-level, and global molecular properties, ensuring comprehensive molecular representation.

\begin{table}[h]
\centering
\caption{Feature Types and Descriptions.}
\label{tab:feature_types}
\begin{tabularx}{\textwidth}{|l|l|X|}
\hline
\textbf{Feature Type} & \textbf{Feature Name} & \textbf{Description} \\
\hline
\multirow{6}{*}{Node Features (Atoms)} 
    & Atomic Number & Unique identifier for each element. \\
    & Hybridization & Bonding state (e.g., sp, sp2, sp3). \\
    & Aromaticity & Binary indicator of aromatic rings. \\
    & Formal Charge & Net charge on the atom. \\
    & Total Hydrogen Count & Number of hydrogen atoms attached. \\
    & Degree & Number of bonds formed by the atom. \\
\hline
\multirow{4}{*}{Edge Features (Bonds)} 
    & Bond Type & Encoded as an integer (single, double, triple, aromatic). \\
    & Conjugation & Binary indicator (1 if conjugated, 0 otherwise). \\
    & Aromaticity & Binary indicator (1 if part of an aromatic system, 0 otherwise). \\
    & Stereochemistry & Encodes bond orientation in 3D space. \\
\hline
\multirow{3}{*}{Global Molecular Features} 
    & Molecular Weight & Total molecular mass. \\
    & AlogP & Logarithm of partition coefficient. \\
    & Lipinski Violations & Number of violations of Lipinski’s Rule of 5. \\
\hline
\end{tabularx}
\end{table}

Subsequently, each compound in the dataset was systematically converted into a graph representation suitable for deep learning. Atomic and bond features were extracted to capture essential structural information such as atomic connectivity, bond order, and molecular topology, ensuring accurate molecular representation. Feature extraction and graph construction were performed using established cheminformatics and graph learning libraries, with extracted node and edge features verified across multiple molecules to confirm their correctness and compatibility with GNN frameworks.

\begin{figure}[H]
    \centering
    \includegraphics[width=0.8\textwidth, height=0.3\textheight]{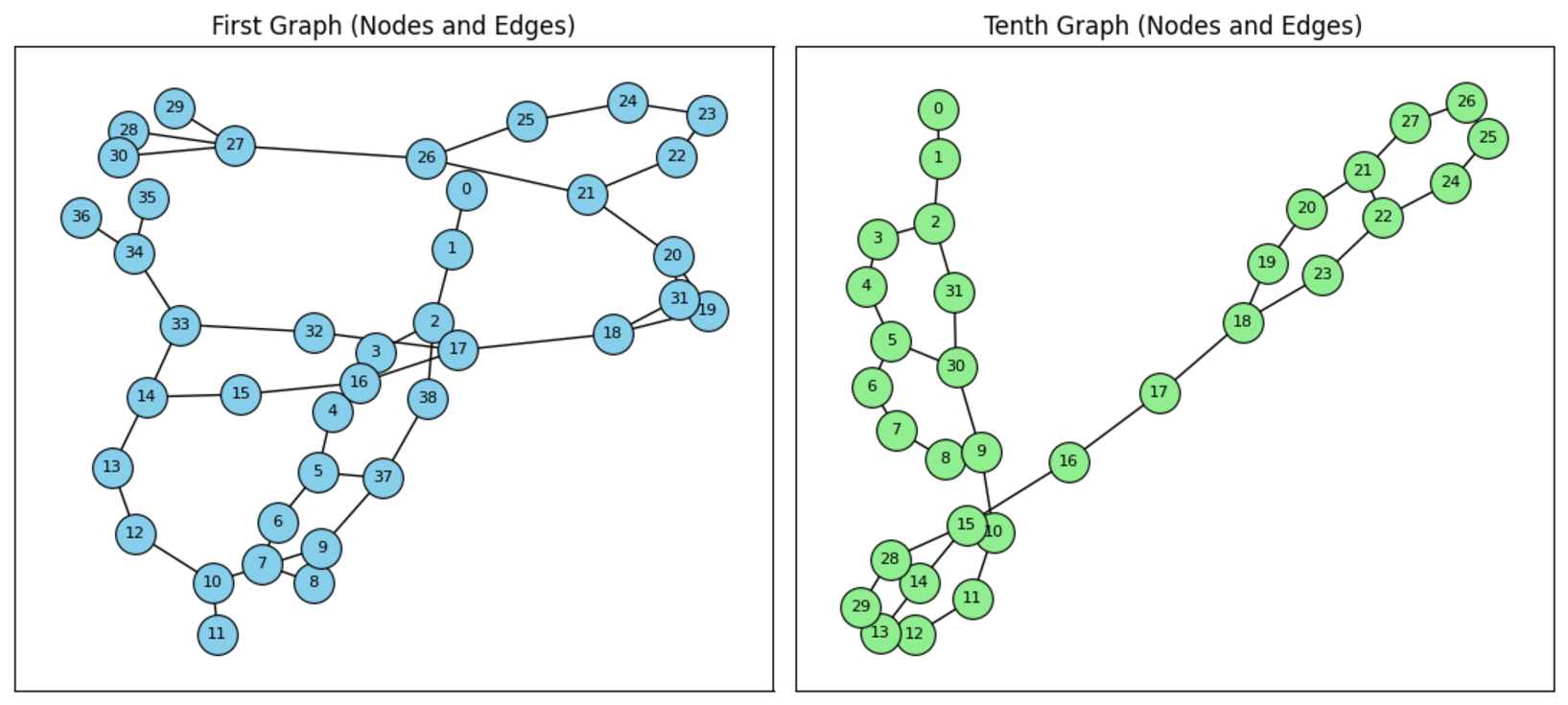}
    \caption{Graph-based molecular representations for selected compounds.}
    \label{Graph-based molecular representations for selected compounds}
\end{figure}

To further validate the conversion process, Figure~3 presents the generated graph structures for the first and tenth compounds in the dataset. The first compound corresponds to a Ciprofloxacin derivative, a fluoroquinolone-class antibiotic targeting bacterial DNA gyrase, while the tenth compound corresponds to a Flumequine derivative, another antibacterial agent interfering with DNA replication. These visualizations confirm that the feature extraction pipeline successfully captures critical chemical features, preserving molecular integrity within a graph-based format suitable for GNN-based learning.

In the constructed molecular graphs, each atom was characterized using a six-dimensional feature vector, as defined in Equation~\eqref{eq:node_features}:
\begin{equation}
    h_v = [Z_v, d_v, q_v, A_v, H_v, H_v^{\text{hyb}}]
\label{eq:node_features}
\end{equation}
where:
\begin{align*}
    Z_v & : \text{ Atomic number}, \\
    d_v & : \text{ Degree (number of bonds)}, \\
    q_v & : \text{ Formal charge}, \\
    A_v & : \text{ Aromaticity indicator } (A_v = 1 \text{ if aromatic, otherwise } 0), \\
    H_v & : \text{ Total number of hydrogen atoms attached}, \\
    H_v^{\text{hyb}} & : \text{ Hybridization state (sp, sp}^2\text{, sp}^3\text{)}.
\end{align*}

Similarly, each chemical bond was encoded using a four-dimensional edge feature vector, as described in Equation~\eqref{eq:edge_features}:

\begin{equation}
    e_{uv} = [T_{uv}, C_{uv}, A_{uv}, S_{uv}]
\label{eq:edge_features}
\end{equation}
where:
\begin{align*}
    T_{uv} & : \text{ Bond type (single, double, triple, aromatic)}, \\
    C_{uv} & : \text{ Conjugation indicator}, \\
    A_{uv} & : \text{ Aromatic bond indicator}, \\
    S_{uv} & : \text{ Encodes the stereochemistry of the bond}.
\end{align*}
Thus, each atom and bond in the molecular graph was systematically mapped to structured feature vectors, preserving critical chemical connectivity and enabling effective learning within the GNN framework.
   
    \section{Results}
    \subsection{Graph-Based Molecular Representation}
After feature extraction, each molecular structure was parsed from SMILES notation into graph-based representations. The node feature matrix \( X \) (of dimension \( N \times 6 \)) stores atomic-level properties, while the edge index tensor \( E \) (of dimension \( 2 \times M \)) encodes the connectivity between atoms. Correspondingly, the edge feature matrix \( E_{\text{feat}} \) (of dimension \( M \times 4 \)) represents bond attributes such as bond type and conjugation. Additionally, a global feature vector \( G \) (of dimension \( 1 \times k \)) was generated for each molecule. Formally, as shown in Equation~(5), the molecular graph representation is defined as:
\[
G = (X, E, E_{\text{feat}}, G_{\text{feat}})
\tag{5}
\]
Table~\ref{tab:graph_representation} presents the graph-based molecular representations for selected compounds, detailing the number of nodes, edges, and extracted features. 

\begin{table}[h]
\centering
\caption{Graph Representation of Selected Molecules.}
\label{tab:graph_representation}
\begin{tabularx}{\textwidth}{|c|c|c|c|X|X|c|}
\hline
\textbf{Graph} & \textbf{Num of} & \textbf{Num of} & \textbf{Node} & \textbf{Edge} & \textbf{Edge} & \textbf{Global} \\
\textbf{} & \textbf{Nodes} & \textbf{Edges} & \textbf{Feature} & \textbf{Index} & \textbf{Attribute} & \textbf{Feature} \\
\hline
1  & 39 & 86 & 6 & (2,86) & (86,4) & 3 \\
2  & 37 & 82 & 6 & (2,82) & (82,4) & 3 \\
3  & 25 & 54 & 6 & (2,54) & (54,4) & 3 \\
4  & 31 & 68 & 6 & (2,68) & (68,4) & 3 \\
5  & 35 & 76 & 6 & (2,76) & (76,4) & 3 \\
6  & 27 & 58 & 6 & (2,58) & (58,4) & 3 \\
7  & 38 & 84 & 6 & (2,84) & (84,4) & 3 \\
8  & 26 & 56 & 6 & (2,56) & (56,4) & 3 \\
9  & 38 & 84 & 6 & (2,84) & (84,4) & 3 \\
10 & 32 & 72 & 6 & (2,72) & (72,4) & 3 \\
\hline
\end{tabularx}
\end{table}

Each molecule was thus transformed into a graph structure comprising nodes (atoms), edges (bonds), and associated features. The structure of the proposed GNN model, which processes these graph representations, is summarized in Table~\ref{tab:gnn_architecture}. The architecture is designed to effectively capture both local atomic interactions and global molecular properties, enabling accurate bioactivity prediction and supporting molecular graph generation.

\begin{table}[h]
\centering
\small
\setlength{\tabcolsep}{5pt}
\renewcommand{\arraystretch}{0.9}
\caption{Proposed GNN Model Architecture.}
\begin{tabular}{|c|c|c|c|}
\hline
\textbf{Layer} & \textbf{Type} & \textbf{Input Dim} & \textbf{Output Dim} \\  
\hline
Conv1  & GCNConv  & 6    & 256  \\  
Conv2  & GCNConv  & 256  & 256  \\  
Conv3  & GCNConv  & 256  & 256  \\  
FC1    & Linear   & 259  & 256  \\  
FC2    & Linear   & 256  & 128  \\  
FC3    & Linear   & 128  & 1    \\  
Dropout & Regularization & -    & -    \\  
\hline
\end{tabular}
\label{tab:gnn_architecture}
\end{table}

The trained GNN model serves as the foundational predictive engine for the GVAE based drug discovery framework, where learned molecular embeddings are leveraged to generate novel antibiotic candidates.\par

\subsection{Hyperparameter Tuning and Model Optimization}
To optimize the predictive performance of the proposed GNN model, an extensive hyperparameter search was conducted to identify the best configuration. Various combinations of batch size, dropout rate, hidden dimensions, and learning rate were evaluated, with model performance assessed based on the Root Mean Squared Error (RMSE) on the test set. The tested hyperparameter configurations and their corresponding RMSE values are summarized in Table~\ref{tab:hyperparameter_tuning}.

\begin{table}[h]
\centering
\caption{Hyperparameter Tuning Results for GNN Model.}
\label{tab:hyperparameter_tuning}
\begin{tabularx}{\textwidth}{|c|c|X|X|c|}
\hline
 \textbf{Batch Size} & \textbf{Dropout Rate} & \textbf{Hidden Dimensions} & \textbf{Learning Rate} & \textbf{Test RMSE}\\
\hline
 8  & 0.2 & 64  & 0.01  & 1.2892 \\
    16 & 0.1 & 128 & 0.005 & \textbf{1.0604} (Best) \\
    32 & 0.1 & 256 & 0.001 & 1.2143 \\
    16 & 0.3 & 128 & 0.005 & 1.1897 \\
    32 & 0.2 & 256 & 0.005 & 1.1752 \\
\hline
\end{tabularx}
\end{table}

Based on the hyperparameter optimization, the best configuration was achieved with a batch size of 16, a dropout rate of 0.1, hidden dimensions of 128, and a learning rate of 0.005. Using this configuration, the final model was trained for 100 epochs, resulting in evaluation metrics of RMSE = 1.0604, MAE = 0.08314 and $R\textsuperscript{2}$ = 0.7591 on the test set. These results indicate that the optimized model significantly reduced prediction error while improving generalization. The observed improvement in RMSE confirms that the fine-tuned GNN model effectively learned molecular features, and the optimized learning rate contributed to stable convergence.

\subsection{Molecular Bioactivity Prediction }

\begin{figure}[H]
    \centering
    \includegraphics[width=0.8\textwidth, height=0.4\textheight]{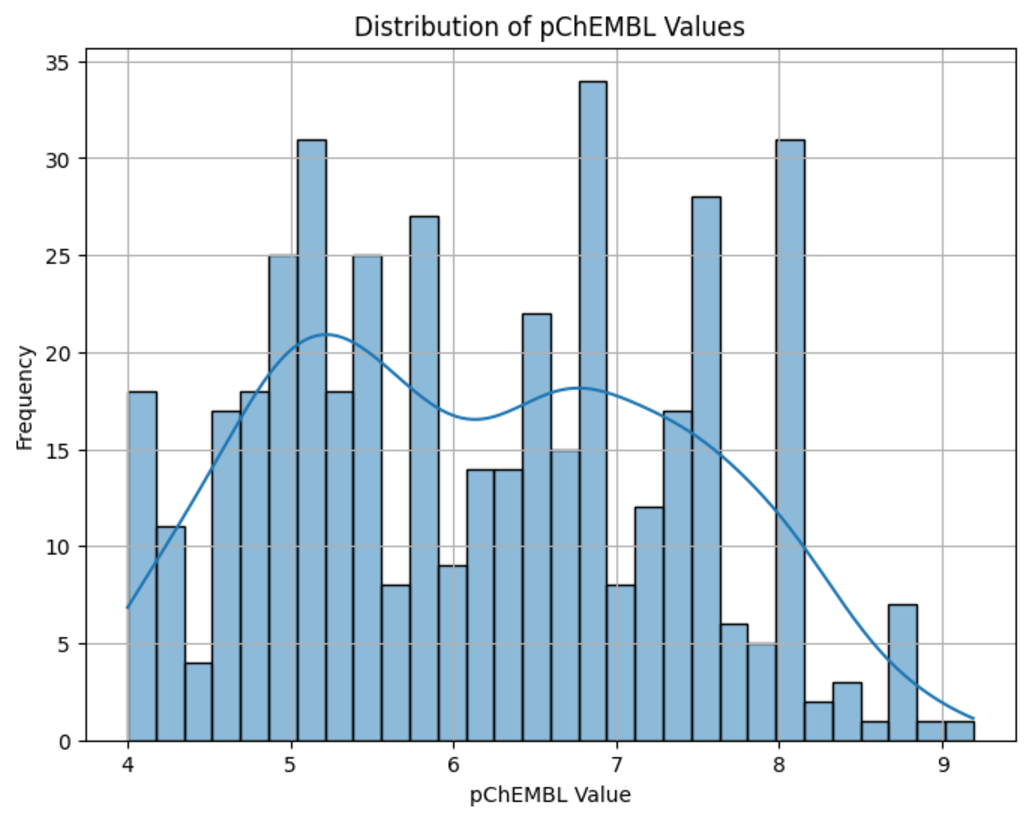}
    \caption{The distribution of pChEMBL Value.}
    \label{Distribution of PChemble Value}
\end{figure}

Following hyperparameter tuning, the optimized GNN model was evaluated on the task of molecular bioactivity prediction using the curated antibiotic dataset. The distribution of pChEMBL values across the dataset is depicted in Figure~\ref{Distribution of PChemble Value}, highlighting the variation in bioactivity levels among the compounds. As shown in this figure, the dataset exhibits a wide range of pChEMBL values, ensuring diversity in bioactivity and minimizing potential biases that could affect model training.
The distribution reveals a significant proportion of compounds with high pChEMBL values, suggesting a dataset rich in potent antibacterial candidates. This diversity in activity levels supports the development of robust and generalizable predictive models.\par

\subsection{Training and Testing Loss Curve Analysis for GNN
}

\begin{figure}[H]
    \centering
    \includegraphics[width=0.8\textwidth, height=0.4\textheight]{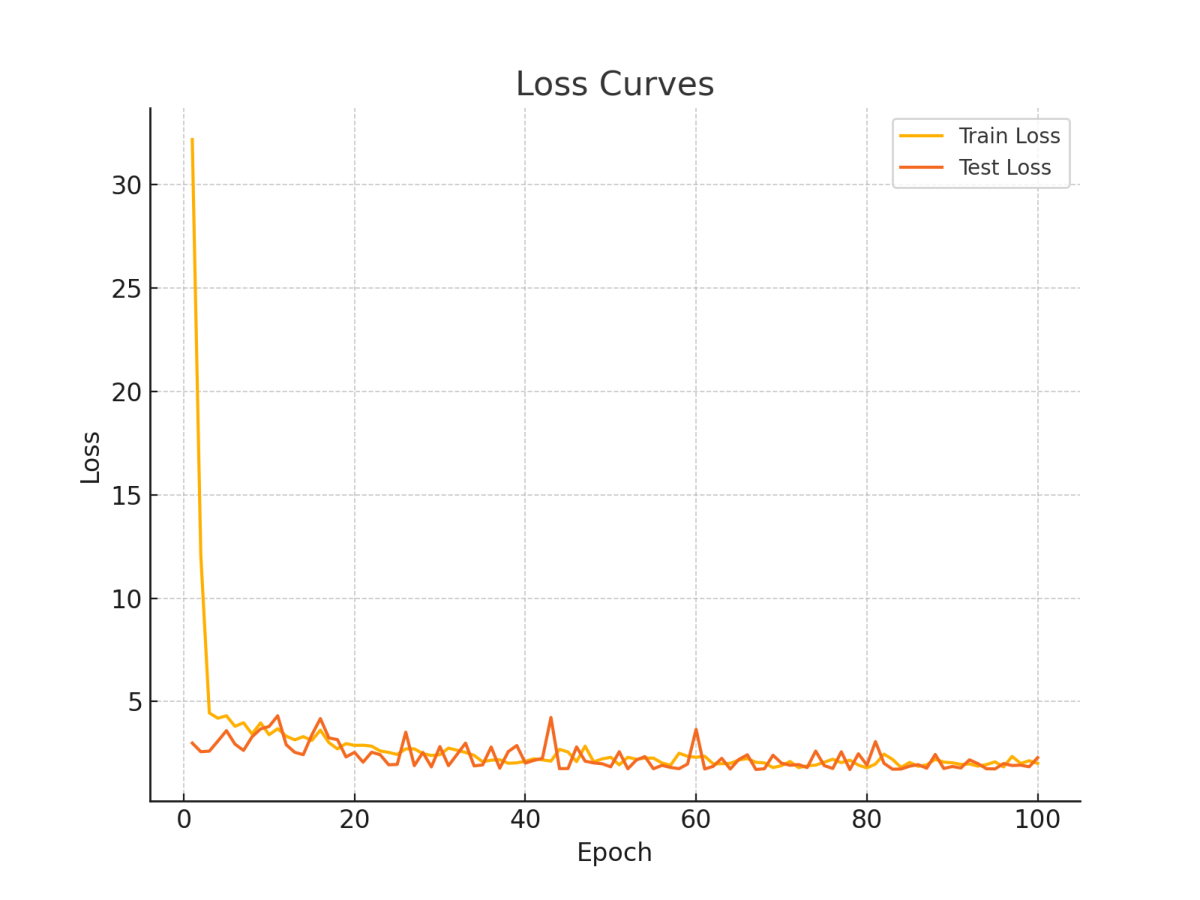}
    \caption{Loss curve analysis for the prediction of pChEMBL values using the GNN model.}
    \label{Loss Curve Analysis}
\end{figure}

The training and testing loss curves for the proposed GNN model are shown in Figure~\ref{Loss Curve Analysis}. These curves illustrate the model’s learning dynamics over 100 epochs, highlighting both training performance and generalization capability. During the initial epochs, the training loss decreases rapidly, indicating effective optimization of model parameters. Similarly, the testing loss exhibits a steep decline, reflecting the model’s ability to generalize to unseen data.
After approximately 20 epochs, both training and testing losses stabilize, suggesting that the model achieved convergence. Throughout the training process, the losses remain closely aligned, with no significant divergence between training and testing losses, indicating that the model avoids overfitting and maintains a good balance between learning and generalization. Minor fluctuations observed in the testing loss after convergence are expected when working with graph-structured data, due to inherent variability in graph features and connectivity. These fluctuations remain within a narrow range, supporting the robustness and stability of the proposed GNN model.

\subsection{Molecular Graph Generation using GVAE}

\begin{figure}[H]
    \centering
    \includegraphics[width=0.8\textwidth, height=0.4\textheight]{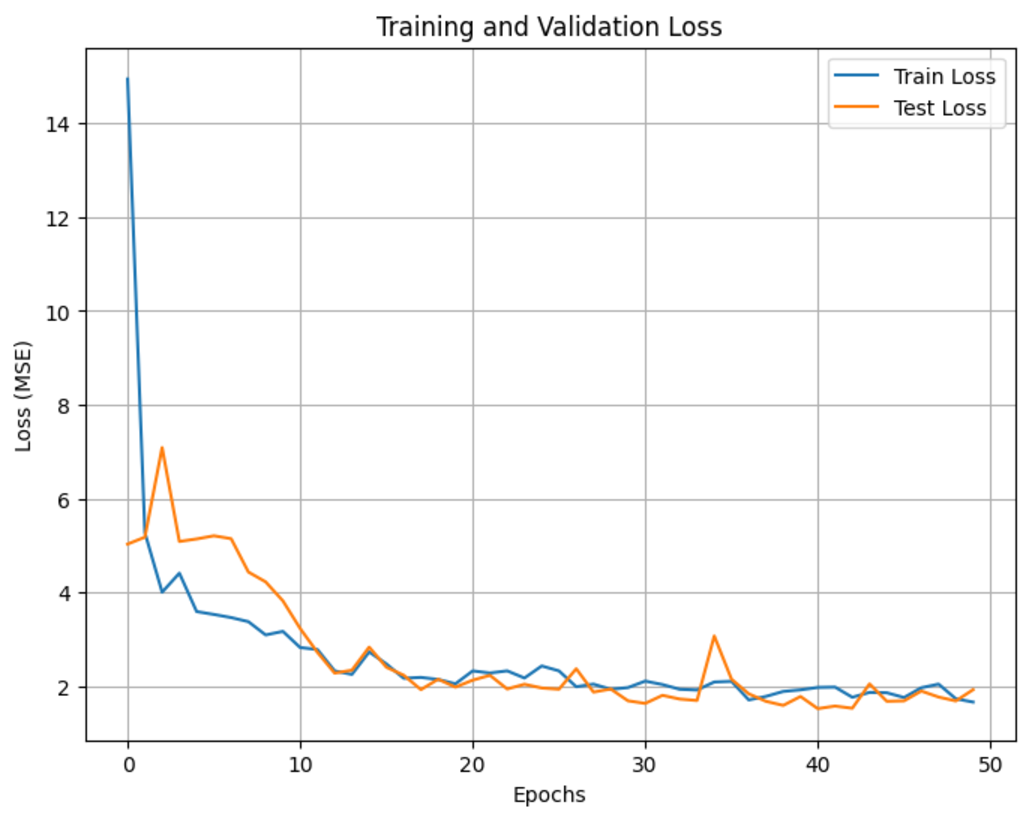}
    \caption{Loss Curve Analysis for GraphVAE Model.}
    \label{Loss Curve Analysis for GraphVAE Model}
\end{figure}

Building upon the predictive capability of the GNN model, a graph generation framework was implemented using a GVAE. 
The training and testing loss curves for the GVAE model over 50 epochs are presented in Figure~\ref{Loss Curve Analysis for GraphVAE Model}. These curves highlight the learning dynamics during the graph generation process. Both training and testing losses decline steeply during the initial epochs, reflecting effective optimization of the encoding and decoding processes. After approximately 15 epochs, the losses stabilize, suggesting convergence. The close alignment between training and testing losses throughout the epochs demonstrates good generalization capability, minimizing the risk of overfitting and ensuring a reliable learned latent space for molecule generation.

\subsection{Molecular Structure Visualization}

\begin{figure}[H]
    \centering
    \includegraphics[width=0.7\textwidth, height=0.4\textheight]{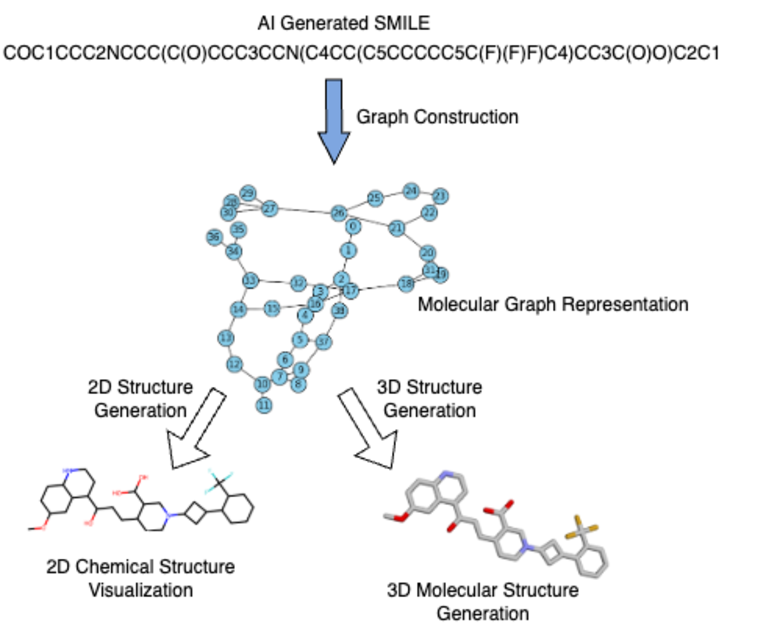}
    \caption{Molecular representation pipeline: from AI-generated SMILES to 2D and 3D structures.}
    \label{Molecular Representation Pipeline}
\end{figure}

The complete molecular generation and visualization pipeline is illustrated in Figure~\ref{Molecular Representation Pipeline}. SMILES representations generated by the GVAE were systematically converted into graph-based formats, followed by 2D chemical structure drawings and 3D molecular visualizations. This multi-stage pipeline enabled comprehensive assessment of the generated molecules, both in terms of atomic connectivity and spatial arrangement.

\subsection{Drug-Likeness Evaluation of the Generated Molecule}

The generated molecule was evaluated for drug-likeness properties based on Lipinski’s Rule of Five criteria. As shown in Table~\ref{tab:lipinski_analysis}, the molecule satisfied the rule's thresholds for lipophilicity (LogP), hydrogen bond donors, hydrogen bond acceptors, and rotatable bonds, with a single violation related to molecular weight. Despite this minor violation, the overall property profile suggests that the molecule retains favorable characteristics for drug candidacy.


\begin{table}[h]
\centering
\caption{Lipinski’s Rule of Five Analysis for the AI Generated Drug.}
\label{tab:lipinski_analysis}
\begin{tabularx}{\textwidth}{|c|c|c|X|}
\hline
\textbf{Property} & \textbf{Lipinski's Rule Threshold} & \textbf{Generated Drug Value} & \textbf{Status} \\
\hline
 Molecular Weight & $\leq 500$ Da & 560.74 Da & \textcolor{red}{\textbf{\ding{55} (Violation)}} \\ \hline
        LogP & $\leq 5$ & 4.32 & \textcolor{green}{\textbf{\ding{51} (Acceptable)}} \\ \hline
        H-Bond Donors & $\leq 5$ & 4 & \textcolor{green}{\textbf{\ding{51} (Acceptable)}} \\ \hline
        H-Bond Acceptors & $\leq 10$ & 6 & \textcolor{green}{\textbf{\ding{51} (Acceptable)}} \\ \hline
        Rotatable Bonds & $\leq 10$ & 8 & \textcolor{green}{\textbf{\ding{51} (Acceptable)}} \\ \hline
\end{tabularx}
\end{table}
Furthermore, the generated molecule was evaluated using the trained GNN model, yielding a predicted pChEMBL value of 6.11. This relatively high predicted bioactivity supports the potential of the generated compound as a novel antibiotic candidate and confirms the effectiveness of the GNN-GVAE framework in AI-driven drug discovery.

\section{Discussion}
This study demonstrates the applicability of a GNN–GVAE pipeline as a case study for DNA-gyrase inhibitor antibiotic discovery using a limited but curated subset of ChEMBL data. The results highlight how graph-based deep learning models can effectively capture molecular structure–activity relationships and support the generation of chemically plausible candidate molecules, even under data-scarce conditions that are common in target-specific antibiotic discovery. While the proposed framework does not introduce a novel neural architecture, it illustrates how existing graph-based predictive and generative models can be systematically combined and adapted for a specific antibacterial mechanism of action. The GNN-based QSAR model achieved reasonable predictive performance $(RMSE = 1.0604, 
R^2=0.7591)$, indicating that the learned graph representations successfully encoded relevant structural and physicochemical features associated with DNA-gyrase inhibition. The close alignment between training and testing loss curves suggests that the applied regularisation strategies and SMILES-based data augmentation mitigated overfitting, despite the relatively small number of unique molecules. These findings are consistent with previous studies showing that GNNs can outperform traditional descriptor-based models when molecular topology plays a central role in bioactivity determination.

A key contribution of this work lies in addressing the data scarcity challenge through systematic SMILES-based augmentation. By expanding the original dataset of approximately 450 molecules to 9,000 graph instances, the effective training diversity was substantially increased without introducing artificial labels or chemically invalid structures. This augmentation strategy proved critical for stabilising both the predictive GNN and the generative GVAE models. However, it should be emphasised that augmented samples do not represent new experimental compounds; rather, they enhance representation learning by exposing the models to alternative valid encodings of the same molecular structures. The GVAE component enabled exploration beyond the original chemical space by learning a continuous latent representation of DNA-gyrase inhibitor–like molecules. Generated compounds were chemically valid, visually coherent, and largely compliant with Lipinski’s Rule of Five, with only minor violations observed. The predicted pChEMBL values for selected generated molecules further suggest that the GVAE was able to sample regions of latent space associated with favourable bioactivity. Importantly, this generative capability complements the predictive GNN by proposing novel candidates that retain key structural motifs observed in known DNA-gyrase inhibitors, such as quinolone-like scaffolds.

Despite these encouraging results, several limitations should be acknowledged. First, the dataset size remains small in terms of unique compounds, and the generative diversity is therefore constrained by the underlying chemical space present in ChEMBL. Second, the study relies on in silico evaluation only; experimental validation and molecular docking against DNA-gyrase were beyond the scope of this work but are essential for confirming biological relevance. Third, the proposed pipeline was not benchmarked against alternative generative models or classical QSAR approaches, as the primary objective was to present a focused case study rather than a comprehensive comparative analysis.

Overall, this work demonstrates that a data-augmented GNN–GVAE pipeline can serve as a practical and interpretable framework for early-stage, target-specific antibiotic discovery. The results highlight both the potential and current limitations of graph-based generative models in low-data regimes. Future work will focus on integrating structure-based constraints, expanding datasets with multi-target annotations, and incorporating experimental feedback loops to further improve the reliability and translational impact of AI-assisted antibiotic discovery.

\section{Conclusion}
This study presents a novel AI-driven framework for DNA-gyrase inhibitor antibiotic discovery by GNN and GVAEs under limited data constraint. By representing molecules as graphs and leveraging deep learning techniques, we demonstrated the feasibility of accurately predicting molecular bioactivity and generating chemically valid, drug-like structures. The proposed GNN model achieved strong predictive performance in estimating pChEMBL values, while the augmented data GVAE model enabled exploration of novel chemical spaces through de novo molecular generation. Integrating predictive and generative capabilities within a unified architecture provides a scalable and efficient pathway for discovering new antibiotics, addressing the limitations of usual GNN-GVAEs. While the challenges limited dataset size and model interpretability has been fixed, the results establish a robust foundation for future work, including larger-scale learning, experimental validation, and XAI integration. Overall, this research highlights the transformative potential of graph-based AI methodologies in accelerating antibiotic discovery with specific function and contributing to the urgent global effort against antimicrobial resistance.
\backmatter

\bibliography{sn-bibliography}

\end{document}